\documentclass{coowa}

\usepackage{mathtools}
\usepackage{algorithm}
\usepackage[noend]{algpseudocode}
\usepackage{enumitem}
\usepackage{float}

\setlist{nosep,leftmargin=*}
\hypersetup{
  pdftitle={ESD: Beyond Data and Model Scaling for Embodied Self-Driving},
  pdfauthor={ESD Project, Model Innovation Team}
}

\title{ESD: Beyond Data and Model Scaling\\for Embodied Self-Driving}

\author{ESD Project, Model Innovation Team}

\affiliation{COOWA Tech Co., Ltd.}

\abstract{
Scaling end-to-end (E2E) autonomous driving typically relies on expanding
  dataset volume or online model capacity. Under standard trajectory imitation,
  however, each logged scene is supervised primarily by a single executed ego
  trajectory, leaving spatial context, short-horizon traffic dynamics, and
  multi-objective behavioral constraints under-exploited. We formulate
  supervision efficiency, defined as maximizing decision-relevant learning
  signals extracted per recorded frame under a fixed dataset, perception
  interface, and onboard inference budget, and instantiate it in ESD
  (Embodied Self-Driving), a compact BEV-to-trajectory planner built around a
  64-token scene bottleneck. ESD couples three offline-concentrated mechanisms:
  (i)~an asymmetric Global + Navigation Query bottleneck (\texttt{32G+32N})
  that separates route-agnostic global context from route-anchored corridor
  retrieval; (ii)~a lightweight, training-only residual world model that trains
  global queries to predict short-horizon dynamic-foreground evolution atop
  detached current geometry at zero runtime cost; and (iii)~DriveOptimizer, a
  post-training gradient coordinator that decomposes auxiliary kinematic,
  safety, and comfort objectives around the primary imitation anchor to prevent
  trajectory drift. Trained on 7.31M planning frames and evaluated on a
  clip-disjoint 7,510-frame benchmark, ESD reduces five-second displacement
  errors ($\text{ADE}_5$/$\text{FDE}_5$) by $21.85\%/23.47\%$ and improves the
  collision-free rate ($\text{NC}$) by $5.62$ percentage points (to $96.74\%$)
  over a homogeneous 64-token baseline, while operating within $10.21\,\text{M}$
  active parameters and $18.23\,\text{ms}$ FP32 latency on a single A100 GPU.
  These results show that structured spatial, temporal, and gradient-level
  supervision can substantially improve E2E planning accuracy and safety within
  a nearly unchanged online footprint and a fixed training corpus.
}

\date{\today}
\checkdata[Project]{\url{https://github.com/COOWAI/ESD}}

\begin{document}

\maketitle


\section{Introduction}
\label{sec:introduction}

End-to-end (E2E) autonomous driving optimizes vehicle planning directly from environmental observations and navigation intent, reducing hand-engineered interfaces across perception, prediction, and planning~\cite{uniad,vad,drivetransformer,diffusiondrive}. Recent advances have focused primarily on two scaling axes: expanding real-world driving corpora~\cite{pseudosim,wode2e} and enlarging model capacity through multimodal or world-model pretraining~\cite{emma,s4driver,law,world4drive,bevworld}. Yet under standard imitation learning, each recorded observation is supervised predominantly by a single executed ego trajectory, leaving spatial interactions, boundary constraints, and short-horizon traffic evolution under-exploited. Because production deployment operates atop a fixed perception interface under strict onboard latency ceilings, we pose an orthogonal question beyond scaling data and model size:

\needspace{3\baselineskip}
\begin{quote}
\textit{Without increasing dataset volume or online model capacity, how can an E2E planner extract substantially denser decision-relevant supervision from each recorded observation?}
\end{quote}

\begin{figure}[tbp]
  \centering
  \includegraphics[width=0.98\textwidth]{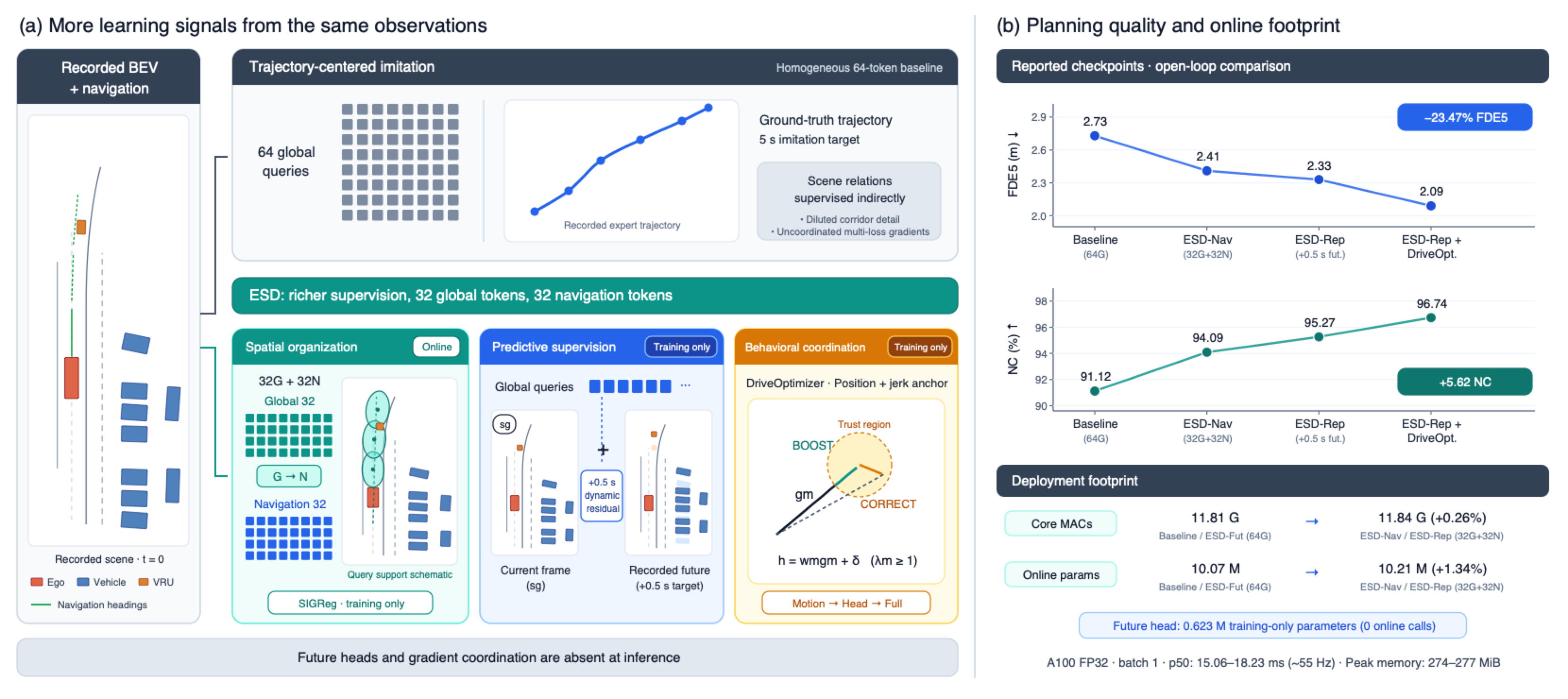}
  \caption{\textbf{Supervision efficiency in ESD.}
  \textbf{(a)}~Compared with trajectory-centered imitation on a homogeneous 64-token bottleneck (\textbf{Baseline}, \texttt{64G}), \textbf{ESD} extracts denser spatial (\textbf{ESD-Nav}, \texttt{32G+32N}), temporal (\textbf{ESD-Rep}, adding a lightweight training-only $+0.5\,\text{s}$ residual world model), and behavioral (\textbf{DriveOptimizer}) learning signals from the same recorded observations without adding inference branches.
  \textbf{(b)}~Across 7,510 validation frames, progressive supervision reduces $\text{FDE}_5$ by $23.47\%$ and improves collision-free rates ($\text{NC}$) by $5.62\text{--}6.06$ percentage points while adding only $+0.26\%$ core MACs and $+1.34\%$ online parameters.}
  \label{fig:esd_teaser}
\end{figure}

We define this direction as \textbf{supervision efficiency}: maximizing planning capability under a fixed recording inventory, an unchanged runtime input interface, and a constant onboard inference budget by concentrating additional supervision and computation offline. We instantiate this paradigm in \textbf{ESD} (\textbf{E}mbodied \textbf{S}elf-\textbf{D}riving; Figure~\ref{fig:esd_teaser}), a compact BEV-to-trajectory planner evaluated on 7.31M training frames (402,703 clips) and a clip-disjoint 7,510-frame benchmark (1,935 clips). Within $10.21\,\text{M}$ active parameters, $11.84\,\text{G}$ core MACs, and $18.23\,\text{ms}$ median FP32 latency on a single A100 GPU, ESD achieves substantial gains in both trajectory accuracy and collision safety (Figure~\ref{fig:esd_teaser}(b)).

Specifically, ESD addresses three core supervision bottlenecks across representation learning and behavioral post-training within a metric bird's-eye-view (BEV) frame~\cite{uniad,vad}, yielding three main contributions (Figure~\ref{fig:esd_teaser}(a)):
\begin{enumerate}
  \item \textbf{Spatial corridor selectivity via an asymmetric query bottleneck (\texttt{32G+32N}).} Compressing multiscale BEV features into a homogeneous route-agnostic query pool dilutes high-resolution geometry along the intended driving corridor, whereas conditioning all tokens globally on navigation invites causal shortcut exploitation~\cite{lead}. ESD partitions the fixed 64-token Q-Former bottleneck into 32 route-agnostic global queries and 32 route-anchored corridor queries connected by unidirectional global-to-navigation attention ($G\to N$) and group-wise anti-collapse regularization~\cite{lejepa}.
  \item \textbf{Temporal anticipation via a lightweight training-only residual world model.} Ego-trajectory imitation provides weak supervision for surrounding traffic dynamics, while online world models add rollout latency and generic latent world models spend capacity reconstructing static background geometry. ESD introduces a current-anchored short-horizon residual world model that copies detached static road layout and trains global planning queries to predict dynamic-foreground transitions atop detached current features, distilling temporal foresight into the scene bottleneck at zero runtime overhead.
  \item \textbf{Multi-objective behavioral post-training via DriveOptimizer.} Fine-tuning a pre-trained planner on the \emph{same training corpus} with explicit collision, kinematic, curb, and comfort losses improves safety margins, but linearly summing their gradients in standard optimizers (e.g., AdamW) allows repulsive penalties to deflect trajectories away from expert demonstrations. \textbf{DriveOptimizer} anchors updates to joint position and demonstration-jerk imitation, projects kinematic and collision gradients positively onto the anchor to modulate step magnitude, and confines curb and comfort corrections within conflict-averse trust regions~\cite{cagrad}.
\end{enumerate}

\section{Data}
\label{sec:data}

\subsection{Corpus and Annotations}
Our real-world driving corpus consists of two strictly clip-disjoint partitions: a training set of \textbf{7,311,223 unique planning frames from 402,703 contiguous clips} (used for both representation learning and behavioral post-training) and a frozen validation benchmark of \textbf{7,510 planning frames from 1,935 clips}. No recording clip is shared across splits, preventing temporal or environmental leakage. Within each clip, an \emph{entry} denotes a curated maneuver or driving-event interval, and a \emph{planning frame} denotes a unique sampled clip--timestamp instance containing multi-frame semantic BEV observations, route navigation priors, ego kinematics, and five-second future trajectory targets.

Training entries are organized into two frame-disjoint subsets: \textbf{Action}, encompassing nine mutually exclusive interactive maneuver categories, and \textbf{Other}, capturing routine nominal driving outside curated maneuver intervals. Each planning frame inherits the maneuver label of its entry, while a contiguous clip may contribute frames to both subsets. Figure~\ref{fig:data_overview} summarizes the corpus composition. Planning frames are sampled primarily at $0.5\,\text{s}$ intervals (five sensor steps at a nominal $10\,\text{Hz}$ recording rate), with exact recorded timestamps determining inter-frame temporal lags.

\subsection{Training Composition}
\begin{figure}[tbp]
  \centering
  \includegraphics[width=0.94\textwidth]{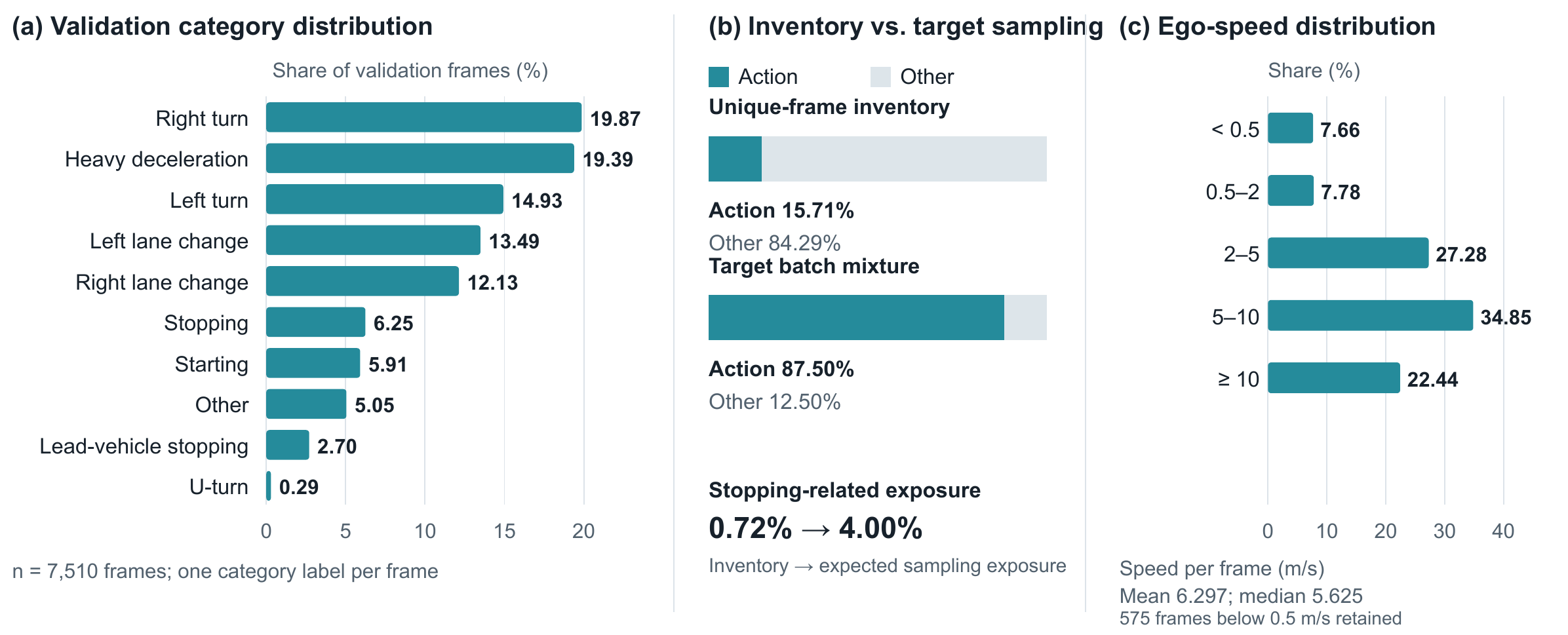}
  \caption{Data composition. (a) Complete category coverage over all 7,510 validation frames across the nine interactive \textbf{Action} categories and nominal \textbf{Other} driving (one mutually exclusive label per frame). (b) Unique training-frame inventory versus the target sampling mixture; the latter changes sampling exposure rather than unique corpus size. (c) Ego-speed distribution at validation frames, retained without a minimum-speed cutoff.}
  \label{fig:data_overview}
\end{figure}

In natural driving logs, steady-state nominal cruising dominates raw frame counts ($84.29\%$ \textbf{Other} versus $15.71\%$ \textbf{Action}). To concentrate optimization exposure on decision-critical maneuvers without altering the underlying corpus inventory, our two-source training sampler draws \textbf{87.5\% Action and 12.5\% Other} frames while preserving relative category frequencies within each subset (Figure~\ref{fig:data_overview}(b)). Experimental configurations and post-training protocols are summarized in Section~\ref{sec:exp_protocol}.

\subsection{Validation Protocol and Coverage}
Every frame in the 7,510-frame validation benchmark carries one of 10 mutually exclusive labels: the nine interactive \textbf{Action} categories plus nominal \textbf{Other} driving (Figure~\ref{fig:data_overview}(a); per-category counts in Table~\ref{tab:exp_actions}). All validation frames are verified for complete $5\,\text{s}$ ego-trajectory ground truth, multi-agent bounding-box annotations, and valid road-boundary geometry. To ensure aggregate metrics reflect the full deployment operating envelope, no minimum-speed or route-completeness filter is applied: stationary holds, low-speed launch transitions (Figure~\ref{fig:data_overview}(c)), and unmapped route segments with absent navigation priors ($r_t=\mathbf{0}$) are all retained in the benchmark.

\section{Methodology}
\label{sec:methodology}

\subsection{Overview}
\label{sec:method-overview}

\begin{figure}[tbp]
  \centering
  \includegraphics[width=0.88\textwidth]{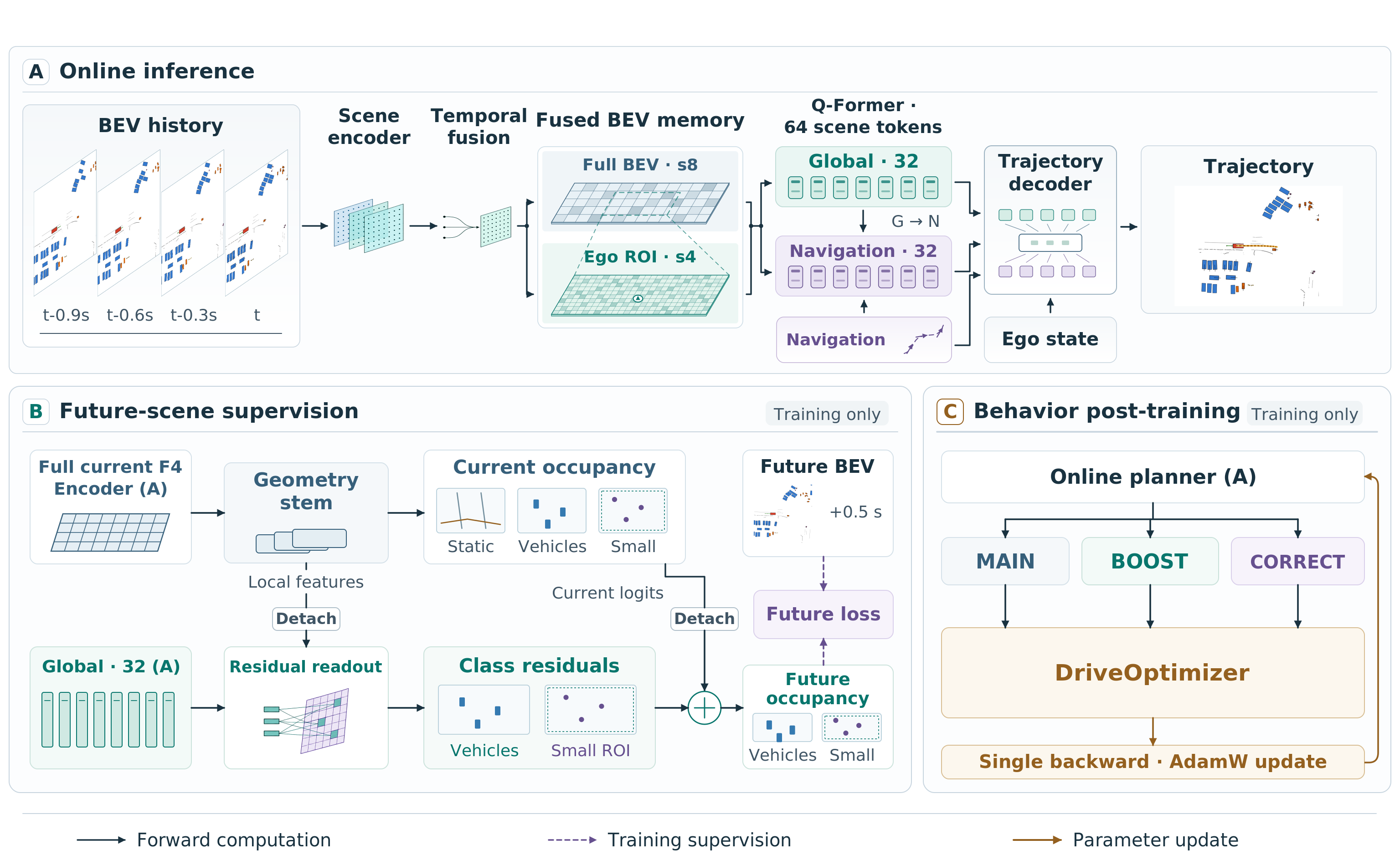}
  \caption{\textbf{Overview of ESD.}
  \textbf{(A) Online inference.} BEV history is encoded and temporally fused into full-scene and near-field memories. A Q-Former compresses these memories into 32 global and 32 navigation-conditioned scene tokens, which support trajectory decoding conditioned on navigation and ego state.
  \textbf{(B) Lightweight residual world model.} A training-only decoder anchors current BEV geometry while global scene queries predict $+0.5\,\text{s}$ state-transition residuals for dynamic categories, supervised by aligned future rasters that are never used as predictor inputs.
  \textbf{(C) Behavior post-training.} DriveOptimizer coordinates imitation and auxiliary behavior objectives through directional boosting and bounded correction, while regularizers retain their ordinary gradients. The combined objective updates the planner through a single backward pass. Components in (B) and (C) are used only during training.}
  \label{fig:esd_overview}
\end{figure}

ESD studies how additional learning signals extracted from recorded observations can support driving within a fixed perception interface and a compact online planner (Figure~\ref{fig:esd_overview}). At time $t$, the planner receives four ego-aligned semantic bird's-eye-view (BEV) observations
\[
\mathcal B_t=\{B_\tau\}_{\tau\in\mathcal H_t},\qquad |\mathcal H_t|=4,
\]
a route navigation prior $r_t$ specifying the intended driving corridor, and current ego velocity and acceleration $s_t=(v_0,a_0)\in\mathbb R^2\times\mathbb R^2$. At $0.2\,\text{s}$ intervals over a $5\,\text{s}$ horizon, it predicts $T=25$ ego-frame positions $\hat P_t=\{\hat p_k\}_{k=1}^T\in\mathbb R^{T\times2}$ in local metric coordinates, with $x$ forward and $y$ left. Road geometry, traffic participants, navigation priors, training-time future targets, and ego trajectories share this metric frame. The BEV interface therefore acts as a decision-native substrate connecting spatial evidence to representation and motion supervision.

Online, multiscale spatiotemporal BEV features are compressed into 64 scene tokens of width $D=256$. The default \texttt{32G+32N} configuration divides this budget between global queries $Z_G\in\mathbb R^{32\times D}$ and navigation-conditioned queries $Z_N\in\mathbb R^{32\times D}$. Global queries summarize scene context independently of navigation, whereas navigation queries use corridor-anchored spatial priors and one-way query attention to read global states without feeding back into them. A dense six-layer trajectory decoder uses eight navigation- and velocity-conditioned planning queries to cross-attend to $[Z_G;Z_N]$ and directly predicts the 25 future ego-frame positions $\hat P_t$. The online and training-time information dependencies are summarized as
\begin{equation}
\label{eq:overview-pathway}
\begin{aligned}
Z_G&=F_G(\mathcal B_t),\qquad Z_N=F_N(\mathcal B_t,r_t;F_G),\qquad
\hat P_t=\Pi([Z_G;Z_N],r_t,s_t),\\
(C_t,\hat C_{t+\Delta})&=\mathcal W(\mathcal B_t,Z_G)\qquad\text{(training only)}.
\end{aligned}
\end{equation}
Here $F_G$ and $F_N$ denote the global and navigation query encoders (with $F_N$ accessing intermediate states of $F_G$ unidirectionally), $\Pi$ denotes the trajectory decoder, and $\mathcal W$ denotes the training-only residual world model that maps current BEV features and global queries $Z_G$ to current semantic geometry $C_t$ and future predictions $\hat C_{t+\Delta}$ at lookahead horizon $\Delta$ (detailed in Section~\ref{sec:predictive-representation-learning}). The global-only reference, denoted \texttt{64G}, assigns all 64 scene tokens to $Z_G$ and omits $Z_N$ while keeping the encoder, eight planning queries, and dense trajectory decoder unchanged.

Sections~\ref{sec:bev-scene-encoding}--\ref{sec:navigation-conditioned-queries} present the multiscale spatiotemporal memory, trajectory decoder, navigation-conditioned readout, and bottleneck regularization; Section~\ref{sec:predictive-representation-learning} specifies the residual world model $\mathcal W$; and Section~\ref{sec:drive-optimizer} presents DriveOptimizer.

\subsection{Compact Spatiotemporal Scene Memory and Trajectory Decoding}
\label{sec:bev-scene-encoding}

\paragraph{Two-scale BEV encoding and near-field ROI.}
Each semantic BEV frame is encoded by the stem and early stages of a compact ConvNeXt V2 Nano backbone~\cite{convnextv2}, with independent $1\times 1$ projections mapping stride-4 and stride-8 features to a uniform width $D=256$ in a compact single-path encoder. Coarse stride-8 features cover the full BEV perception range to preserve distant traffic context, whereas fine stride-4 features are cropped to an ego-centric near-field region of interest (ROI) to retain sharp road-boundary and interactive-agent geometry.

\paragraph{Validity-aware deformable temporal fusion.}
At each scale, temporal fusion aggregates the four historical frames onto the current ego-aligned grid using time-aware deformable attention~\cite{deformabledetr} conditioned on current-to-history appearance and elapsed time. Historical observations are partitioned into recent and longer-horizon temporal subsets to handle differing motion scales, while validity-aware attention masks missing frames, out-of-bounds warps, and padding. A learned gate combines both subsets into a residual update of the current feature map, augmented with metric coordinate embeddings to produce the fused coarse and fine spatiotemporal memories $(M_t^c, M_t^f)$.

\paragraph{Three-layer multiscale Q-Former bottleneck.}
A three-layer query transformer (Q-Former)~\cite{blip2} compresses $(M_t^c, M_t^f)$ into 64 scene tokens of width $D=256$, with each layer applying pre-norm query self-attention, spatial cross-attention, and a feed-forward network. The first two layers cross-attend jointly to both coarse full-scene and fine ROI memories, while the final layer attends exclusively to the fine ROI memory $M_t^f$ to refine near-field interaction detail atop the coarse context retained in the evolving query states.

\paragraph{Dense trajectory decoder.}
Eight learned planning-query seeds $Q_0\in\mathbb R^{8\times D}$ are conditioned per sample on the route navigation prior $r_t$ and speed-normalized ego velocity $v_0$. Six dense decoder layers, each comprising pre-norm cross-attention to the 64 scene tokens and an FFN, refine these planning tokens and project them directly into the future ego-frame trajectory $\hat P_t=\{\hat p_k\}_{k=1}^{T}\in\mathbb R^{T\times2}$ (with output projection parameters $\theta_h$). Discrete velocity, acceleration, and jerk profiles are evaluated across consecutive $\Delta t=0.2\,\text{s}$ steps, making $\hat P_t$ the differentiable common ancestor of position, kinematic, and geometric-clearance losses exploited by DriveOptimizer in Section~\ref{sec:drive-optimizer}.

\subsection{Navigation-Conditioned Query Readout and Bottleneck Regularization}
\label{sec:navigation-conditioned-queries}

\paragraph{Asymmetric global--navigation interaction.}
Global queries (32 in \texttt{32G+32N}, 64 in \texttt{64G}) use learned seeds without spatial anchors or navigation conditioning, whereas the 32 navigation queries are conditioned on the route prior $r_t$. In every Q-Former layer, an asymmetric self-attention mask allows navigation queries to attend to $[Z_G;Z_N]$ while restricting global queries to $Z_G$. Both groups share Q-Former projection weights and receive end-to-end planning gradients, but navigation signals never enter the global forward path.

\paragraph{Corridor-anchored Gaussian support and local residual reads.}
The 32 navigation queries are anchored at metric corridor positions $\{p_i^{\mathrm{nav}}\}_{i=1}^{32}$ distributed along the intended route (spanning longitudinal lookahead stations and lateral lane offsets), with each anchor $p_i^{\mathrm{nav}}$ paired with a local unit tangent vector $u_i$ and leftward unit normal $n_i$ derived from $r_t$. Each navigation seed is conditioned on an embedding of its local route direction. Memory cell $q$ at metric center $x_q$ receives an oriented Gaussian logit bias within a bounded corridor window $(R_\parallel, R_\perp)$:
\begin{equation}
\label{eq:navigation-spatial-bias}
b_{iq}=\begin{cases}
-\dfrac12\left(\dfrac{((x_q-p_i^{\mathrm{nav}})^\top u_i)^2}{\sigma_\parallel^2}
+\dfrac{((x_q-p_i^{\mathrm{nav}})^\top n_i)^2}{\sigma_\perp^2}\right),&
\begin{array}{l}|(x_q-p_i^{\mathrm{nav}})^\top u_i|\le R_\parallel,\\
|(x_q-p_i^{\mathrm{nav}})^\top n_i|\le R_\perp,\end{array}\\[4pt]
-M_{\mathrm{out}},&\text{otherwise},
\end{cases}
\end{equation}
where $(\sigma_\parallel,\sigma_\perp)$ control the longitudinal and lateral bandwidths and $M_{\mathrm{out}}\gg 0$ is a large finite exclusion constant that drives out-of-window softmax weights to zero without introducing attention instabilities. Softmax-normalized bias weights over the selected spatial memory also produce a local feature summary added residually to the navigation queries before and after Q-Former refinement. Anchors whose support windows lie inside the fine near-field ROI read from fine memory, whereas longer-range anchors fall back to coarse full-scene memory; when route guidance is absent ($r_t=\mathbf0$), spatial biases and local residual reads are zeroed so the queries revert gracefully to unconstrained spatial attention.

\paragraph{Group-wise bottleneck regularization ($\mathcal L_q$).}
Specializing a fixed token bottleneck risks slot redundancy and representation collapse. During training, we apply parameter-free, group-wise SIGReg~\cite{lejepa} independently to the planner-visible token groups ($Z_G$ for \texttt{64G}; $Z_G$ and $Z_N$ separately for \texttt{32G+32N}), regularizing each group's across-scene distribution toward an isotropic Gaussian while penalizing within-scene slot correlation. Applying SIGReg separately per group preserves total regularization scale across bottleneck variants and lets us enforce stronger anti-collapse constraints on global tokens without over-constraining corridor-specialized navigation tokens.

\subsection{Lightweight Training-Only Residual World Model}
\label{sec:predictive-representation-learning}

While spatial corridor selectivity sharpens static geometry retrieval, safe interactive planning also requires anticipating how surrounding vehicles, cyclists, and pedestrians will evolve over the near-term horizon. Existing driving world models typically either execute multi-step generative rollouts online during inference~\cite{bevworld,world4drive,wote}, incurring substantial latency, or reconstruct full future frames and generic backbone latents~\cite{law,wajepa}, spending capacity on static background layout without guaranteeing that dynamic object motion is captured in the compact planning tokens. To address both limitations, we formulate predictive scene supervision as a \textbf{lightweight, training-only residual world model} (Figure~\ref{fig:esd_overview}(B)). Structured as a \emph{current-anchored short-horizon dynamic state-transition residual predictor}, it decodes current geometry from the full-resolution current feature map, copies static layout directly, and trains global planning queries $Z_G$ to predict dynamic-category transition residuals over a lookahead horizon $\Delta$ (instantiated at $\Delta=0.5\,\text{s}$ in our experiments to match the $0.5\,\text{s}$ planning-frame interval in Section~\ref{sec:data}). Aligned future BEV rasters are used strictly as offline supervision targets and never as model inputs.

\paragraph{Training-only interface and current-geometry anchor.}
Let $F_t^4$ denote the projected full-scene current-frame stride-4 feature map (width $D=256$) prior to near-field ROI cropping, and let $Z_G\in\mathbb R^{N_G\times D}$ denote the global planning queries ($N_G=64$ for \texttt{64G} and $N_G=32$ for \texttt{32G+32N}). A current-geometry decoder $G$ produces three factorized BEV semantic heads:
\begin{equation}
\label{eq:future-current-geometry}
C_t=G(F_t^4)=\{C_{t,b}\}_{b\in\mathcal B},\qquad
\mathcal B=\{\mathrm{static},\mathrm{large},\mathrm{small}\}.
\end{equation}
The static branch represents curb and lane markings, the large branch captures vehicles across the full BEV canvas, and the small branch focuses on vulnerable road users (cyclists and pedestrians) within the near-field ROI. The current-geometry pathway is supervised by the current BEV raster and serves solely as a training-time spatial coordinate anchor rather than an online planner output.

\paragraph{Query-conditioned dynamic residual transition.}
For each dynamic branch $b\in\mathcal B_{\mathrm{dyn}}=\{\mathrm{large},\mathrm{small}\}$, the world-model transition head detaches both the current feature map and current logits, then constructs coordinate-aware spatial tokens on that branch's grid. A three-layer readout applies spatial cross-attention from these tokens to the global planning queries $Z_G$, followed by a residual feed-forward block:
\begin{equation}
\label{eq:future-query-residual}
\begin{aligned}
H_b^{(0)}&=\operatorname{LN}\!\left(\phi_b(\operatorname{sg}(F_t^4))\right)+P_b,\\
\widetilde H_b^{(\ell)}&=H_b^{(\ell)}+\operatorname{Attn}_\ell(H_b^{(\ell)},Z_G),\\
H_b^{(\ell+1)}&=\widetilde H_b^{(\ell)}+\operatorname{FFN}_\ell(\widetilde H_b^{(\ell)}),\qquad \ell=0,1,2,
\end{aligned}
\end{equation}
where $\phi_b$ is a branch-specific spatial projection, $P_b$ is a metric coordinate encoding, and $\operatorname{sg}(\cdot)$ denotes stop-gradient.

Because static road layout remains fixed in the ego-aligned coordinate frame, the static map is retained from the detached current prediction without consuming query capacity, while each dynamic branch adds a learned state-transition residual $R_{b,c}$ to the current foreground log-odds. Denoting the background class by $c=0$ (anchored at zero logit) and foreground categories by $c>0$, the future world-model logits at horizon $\Delta$ for branch $b$ are
\begin{equation}
\label{eq:future-residual-logits}
\begin{aligned}
\hat C_{t+\Delta,b,0}&=0,\\
\hat C_{t+\Delta,b,c}&=\operatorname{sg}(C_{t,b,c})-\operatorname{sg}(C_{t,b,0})
+R_{b,c}(Z_G,\operatorname{sg}(F_t^4)),\qquad c>0,\\
\hat C_{t+\Delta,\mathrm{static}}&=\operatorname{sg}(C_{t,\mathrm{static}}).
\end{aligned}
\end{equation}
Because both the current-logit anchor and feature input are detached, the future transition objective updates only the residual readout and its upstream global scene queries $Z_G$, not the current-geometry anchor. No future observations, future feature maps, or ground-truth object tracks are provided as inputs to Eqs.~\eqref{eq:future-query-residual}--\eqref{eq:future-residual-logits}.

\paragraph{Masked current/future objective.}
Current and ego-aligned future BEV rasters at horizon $\Delta$ are converted into factorized occupancy and conditional foreground-class targets $(Y_{t,b}, Y_{t+\Delta,b})$ with validity masks $(M_t, M_{t+\Delta})$ excluding unknown, ego, padded, and warp-invalid cells. Both current reconstruction and future prediction minimize the same composite loss combining valid-pixel occupancy ($\ell_{\mathrm{occ}}$), conditional foreground classification ($\ell_{\mathrm{cls}}$), and foreground soft-IoU overlap ($\ell_{\mathrm{ov}}$) with fixed balancing weights $\beta_{\mathrm{cls}},\beta_{\mathrm{ov}}>0$:
\begin{equation}
\label{eq:future-factorized-loss}
\ell_b(C,Y,M)=\ell_{\mathrm{occ}}(C,Y,M)
+\beta_{\mathrm{cls}}\,\ell_{\mathrm{cls}}(C,Y,M)
+\beta_{\mathrm{ov}}\,\ell_{\mathrm{ov}}(C,Y,M).
\end{equation}
The current term covers all three semantic branches, while the learnable future term covers only the two dynamic branches. The representation-stage training objective combines trajectory imitation $\mathcal L_{\mathrm{plan}}$, world-model supervision $\mathcal L_{\mathrm{future}}$, and group-wise bottleneck regularization $\mathcal L_q$ (Section~\ref{sec:navigation-conditioned-queries}):
\begin{equation}
\label{eq:future-supervision-objective}
\begin{aligned}
\mathcal L_{\mathrm{future}}={}&\frac{1}{2|\mathcal B|}\sum_{b\in\mathcal B}
\ell_b(C_{t,b},Y_{t,b},M_t)
+\frac{1}{2|\mathcal B_{\mathrm{dyn}}|}\sum_{b\in\mathcal B_{\mathrm{dyn}}}
\ell_b(\hat C_{t+\Delta,b},Y_{t+\Delta,b},M_{t+\Delta}),\\
\mathcal L={}&\mathcal L_{\mathrm{plan}}
+\lambda_{\mathrm{aux}}(e)\mathcal L_{\mathrm{future}}
+\mathcal L_q.
\end{aligned}
\end{equation}
Here $\mathcal L_{\mathrm{plan}}$ combines validity-masked Smooth L1 position regression with velocity, acceleration, and jerk consistency terms over the $5\,\text{s}$ horizon, and $\lambda_{\mathrm{aux}}(e)$ follows a staged warmup curriculum that introduces world-model supervision gradually while retaining trajectory planning as the primary optimization signal.

\paragraph{Deployment boundary.}
After training, the entire residual world model (the full-resolution $F_t^4$ auxiliary branch, current-geometry decoder $G$, residual transition readout $R_{b,c}$, future BEV targets, and auxiliary losses) is discarded. Inference retains only the online BEV encoder, scene-query bottleneck, navigation/planning readout, and trajectory decoder, distilling short-horizon world-model foresight into the global scene tokens at zero runtime cost.

\subsection{DriveOptimizer: Directional Reinforcement and Bounded Correction}
\label{sec:drive-optimizer}

\begin{figure}[htbp]
  \centering
  \includegraphics[width=0.88\textwidth]{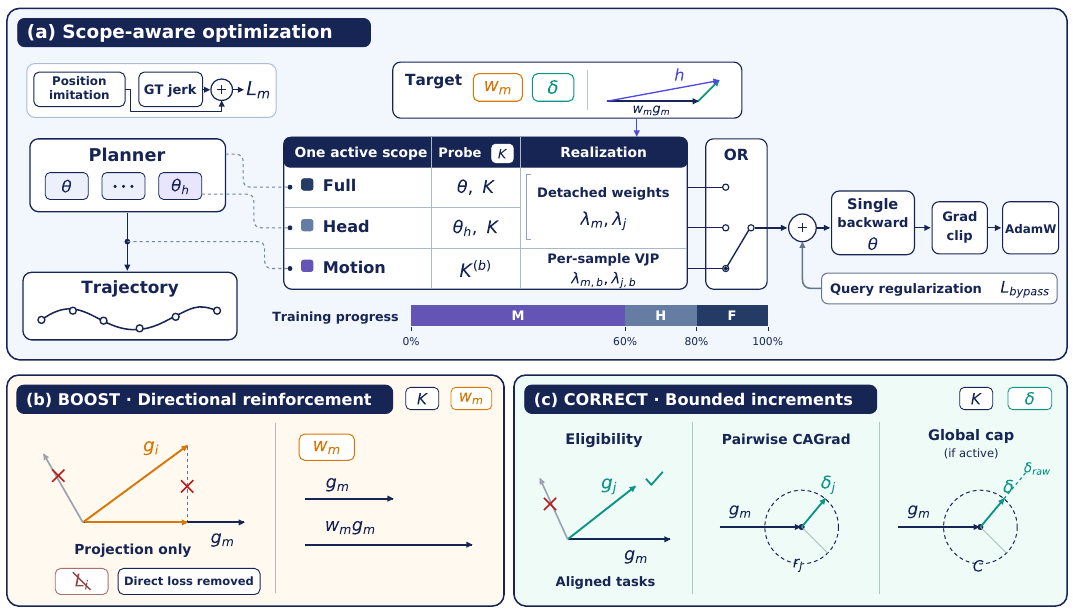}
  \caption{\textbf{DriveOptimizer overview.} Behavioral objectives are organized around the combined position-imitation and demonstration-jerk anchor as directional BOOST signals or bounded CORRECT signals. Their coordination is measured progressively in Motion, Head, and Full probe spaces, while the final update is applied to the trainable planner.}
  \label{fig:driveoptimizer}
\end{figure}

\paragraph{Behavioral objectives and role-based decomposition.}
During behavioral post-training, the planner is fine-tuned on the \emph{same training corpus} used in representation learning by adding kinematic, safety, and comfort objectives alongside demonstration imitation. Directly summing heterogeneous losses with fixed weights allows repulsive safety gradients to deflect updates away from expert demonstrations. To avoid this drift, DriveOptimizer enforces a geometric separation around the imitation anchor: \texttt{BOOST} tasks modulate only the step magnitude along the anchor direction without deflecting it, whereas \texttt{CORRECT} tasks apply strictly trust-region-bounded directional adjustments. Formally, base-weighted objectives are partitioned into three functional roles (\texttt{MAIN}, \texttt{BOOST}, and \texttt{CORRECT}) plus an unprojected \texttt{BYPASS} regularizer (Figure~\ref{fig:driveoptimizer}):
\begin{itemize}
  \item \textbf{\texttt{MAIN} (imitation anchor, $L_m$):} Combines validity-masked Smooth L1 position regression ($L_{\mathrm{reg}}$) and demonstration-jerk alignment ($L_{\mathrm{gt\text{-}jerk}}$) into the primary reference objective $L_m$, with anchor gradient $g_m=\nabla_z L_m$.
  \item \textbf{\texttt{BOOST} (directional reinforcement set, $\mathcal T_{\mathrm{boost}}$):} Comprises speed consistency ($L_{\mathrm{speed}}$), acceleration consistency ($L_{\mathrm{accel}}$), heading and turn-timing alignment ($L_{\mathrm{dir}}$), and separating-axis-theorem (SAT) bounding-box collision avoidance ($L_{\mathrm{sat}}$).
  \item \textbf{\texttt{CORRECT} (bounded correction set, $\mathcal T_{\mathrm{corr}}$):} Comprises temporally weighted road-curb clearance ($L_{\mathrm{curb}}$) and ride comfort ($L_{\mathrm{comf}}$).
  \item \textbf{\texttt{BYPASS} ($L_{\mathrm{bypass}}$):} Global-query SIGReg regularization ($\mathcal L_q$) bypasses gradient projection and retains its standard gradient.
\end{itemize}

\paragraph{Directional reinforcement (\texttt{BOOST}).}
Let $g_i=\nabla_zL_i$ denote the gradient of base-weighted task $i$ with respect to the active probe variable $z$. Tasks in $\mathcal T_{\mathrm{boost}}$ contribute solely by scaling the anchor gradient $g_m$ through their positive projections:
\begin{equation}
\label{eq:drive-boost-coefficients}
\alpha_i=\frac{\langle g_i,g_m\rangle}{\|g_m\|_2^2+\varepsilon},\qquad
w_m=\min\!\left(
W_{\max},\;
1+\sum_{i\in\mathcal T_{\mathrm{boost}}}\omega_i
\bigl[\alpha_i\bigr]_+
\right),
\end{equation}
where $[x]_+=\max(0,x)$, $\omega_i>0$ are task weights, $\varepsilon>0$ ensures numerical stability, and $W_{\max}>1$ bounds the step-size amplification ($w_m\in[1,W_{\max}]$). Once $w_m$ is evaluated, all \texttt{BOOST} terms are omitted from the surrogate backward pass and never inject their raw gradients $\{g_i\}_{i\in\mathcal T_{\mathrm{boost}}}$. Negative projections ($\langle g_i,g_m\rangle<0$) and orthogonal components are thus discarded: kinematic and collision objectives amplify step size when aligned with imitation, but cannot deflect the update off the demonstration anchor.

\paragraph{Bounded correction (\texttt{CORRECT}).}
Tasks in $\mathcal T_{\mathrm{corr}}$ adjust the update direction within per-task relative shift budgets $r_j$ (measured as fractions of $\|g_m\|_2$) and a global trust-region cap $C$. DriveOptimizer first applies a positive-alignment gate: if $\langle g_j,g_m\rangle<0$ (or if either norm vanishes), task $j$ is skipped ($\delta_j=\mathbf 0$). When $\langle g_j,g_m\rangle\ge0$, task $j$ solves a centered two-task CAGrad subproblem~\cite{cagrad} with $g_m$:
\begin{equation}
\label{eq:drive-pairwise-correction}
d_j=\underset{\|d-g_m\|_2\le r_j\|g_m\|_2}
{\arg\max}\;
\min\!\left(\langle g_m,d\rangle,\langle g_j,d\rangle\right),
\qquad \delta_j=d_j-g_m.
\end{equation}
Writing $d=g_m+\delta_j$ with $\|\delta_j\|_2\le r_j\|g_m\|_2$, minimax duality reduces Eq.~\eqref{eq:drive-pairwise-correction} to a one-dimensional convex interpolation $u_j(\alpha)=(1-\alpha)g_m+\alpha g_j$ on $\alpha\in[0,1]$ with an exact $O(1)$ closed-form solution $\alpha_j^*\in[0,1]$:
\[
\delta_j=\frac{r_j\|g_m\|_2}{\|u_j(\alpha_j^*)\|_2}\bigl((1-\alpha_j^*)g_m+\alpha_j^* g_j\bigr)
=\mu_{j,m}g_m+\mu_j g_j,\qquad \mu_{j,m}\ge 0,\quad \mu_j\ge 0.
\]
The pairwise increments are summed and bounded by the global shift budget $C$:
\begin{equation}
\label{eq:drive-correction-budget}
\begin{aligned}
\delta_{\mathrm{raw}}&=\sum_{j\in\mathcal T_{\mathrm{corr}}}\delta_j,\qquad
\kappa=\min\!\left(1,\dfrac{C\|g_m\|_2}{\|\delta_{\mathrm{raw}}\|_2+\varepsilon}\right),\qquad
\delta=\kappa\delta_{\mathrm{raw}}.
\end{aligned}
\end{equation}
With net anchor contribution $c_0 = 1 + \kappa\sum_{j\in\mathcal T_{\mathrm{corr}}}\mu_{j,m} \ge 1$ and task weights $c_j = \kappa\mu_j \ge 0$, the coordinated gradient $h=w_m g_m + \delta$ reduces to detached scalar combination coefficients:
\begin{equation}
\label{eq:drive-coordinated-gradient}
h=\lambda_mg_m+\sum_{j\in\mathcal T_{\mathrm{corr}}}\lambda_jg_j,
\qquad \lambda_m=w_m+c_0-1\ge1,\quad \lambda_j=c_j\ge0.
\end{equation}

\paragraph{Progressive probe spaces.}
Across behavioral post-training, the probe variable $z$ transitions progressively from \texttt{Motion} (early phase) to \texttt{Head} (intermediate phase) and \texttt{Full} (final refinement), changing only where gradient inner products are measured while updating all trainable parameters. In the \texttt{Head} and \texttt{Full} scopes, gradients are probed on the decoder output parameters ($z=\theta_h$) and all trainable parameters ($z=\theta$), respectively, yielding batch-shared detached coefficients $(\lambda_m,\{\lambda_j\})$ applied in a single backward pass via
\begin{equation}
\label{eq:drive-param-surrogate}
L_{\mathrm{surrogate}} = \lambda_m L_m + \sum_{j\in\mathcal T_{\mathrm{corr}}}\lambda_j L_j + L_{\mathrm{bypass}}.
\end{equation}
In the \texttt{Motion} scope, gradients are instead probed per sample with respect to the predicted trajectory tensor $z=\hat P_t\in\mathbb R^{B\times T\times 2}$, yielding sample-specific detached coefficients $(\lambda_{m,b},\{\lambda_{j,b}\})$ that adapt coordination to each driving scenario and are applied in an analogous single backward pass via the batch-averaged per-sample weighted surrogate of Eq.~\eqref{eq:drive-param-surrogate}.

\section{Experiments}
\label{sec:exp_v6}

We evaluate ESD on the 7,510-frame validation benchmark (Section~\ref{sec:data}) to answer three questions: (i)~how asymmetric corridor queries and the lightweight training-only residual world model improve scene representations under a fixed 64-token bottleneck (Section~\ref{sec:exp_components}); (ii)~how anchor-guided gradient decomposition in DriveOptimizer resolves the optimization trade-off between trajectory imitation precision and collision avoidance during behavioral post-training (Section~\ref{sec:exp_posttraining}); and (iii)~how these mechanisms generalize across diverse interactive maneuvers and real-world deployment constraints (Sections~\ref{sec:exp_actions}--\ref{sec:exp_qualitative}). Because trajectory precision and obstacle clearance are tightly coupled, all comparisons jointly report multi-horizon displacement errors alongside decomposed collision-free rates.

\subsection{Experimental Setup}\label{sec:exp_protocol}

\textbf{Protocol and metrics.} All models are evaluated on the clip-disjoint 7,510-frame validation benchmark in FP32 precision using identical four-frame semantic BEV histories, route navigation priors, and ego states. Planning performance is assessed jointly along two axes: (i)~\emph{trajectory precision}, measured by three- and five-second average and final displacement errors ($\text{ADE}_3$, $\text{ADE}_5$, $\text{FDE}_3$, and $\text{FDE}_5$, in meters); and (ii)~\emph{safety, compliance, and progress}, measured over the $5\,\text{s}$ horizon by dynamic agent ($\text{Dyn.\ NC}$), static boundary/obstacle ($\text{Stat.\ NC}$), and joint ($\text{Total NC}$) collision-free rates, alongside drivable-area compliance ($\text{DAC}$), time-to-collision safety ($\text{TTC}$), and normalized ego progress ($\text{EP}$), all in percentages.\footnote{Tables~\ref{tab:exp_components}--\ref{tab:exp_actions_post} round displacement errors to $0.01\,\text{m}$ for readability, whereas relative percentage changes in the text are computed from unrounded FP32 (non-TF32) evaluation outputs.}

\textbf{Model configurations and training.} All compared planners share the same perception interface, multiscale spatiotemporal memory, 64-token Q-Former capacity ($D=256$), and six-layer dense trajectory decoder ($10.07\text{--}10.21\,\text{M}$ online parameters; Section~\ref{sec:exp_efficiency}). At the representation stage, we compare four variants trained on the 7.31M-frame corpus under the $87.5\%$ \textbf{Action} / $12.5\%$ \textbf{Other} sampling mixture:
\begin{itemize}
  \item \textbf{Baseline} (\texttt{64G}): 64 route-agnostic global queries ($Z_G$) trained with trajectory imitation and $\mathcal{L}_q$.
  \item \textbf{ESD-Nav} (\texttt{32G+32N}): 32 global queries ($Z_G$) and 32 corridor-anchored navigation queries ($Z_N$) with unidirectional $G\to N$ attention (Section~\ref{sec:navigation-conditioned-queries}).
  \item \textbf{ESD-Fut} (\texttt{64G}): \texttt{64G} bottleneck augmented with the lightweight, training-only residual world model instantiated at $\Delta = 0.5\,\text{s}$ (Section~\ref{sec:predictive-representation-learning}).
  \item \textbf{ESD-Rep} (\texttt{32G+32N}): complete representation-stage model integrating the \texttt{32G+32N} bottleneck with the residual world model read out from $Z_G$.
\end{itemize}
In the behavioral post-training stage, converged \textbf{Baseline} and \textbf{ESD-Rep} checkpoints are fine-tuned for 50 epochs on the \emph{same 7.31M-frame corpus and data sampler} under matched mixed-precision (BF16) and cosine learning-rate ($10^{-4}\to 10^{-5}$) schedules using either standard linear scalarization (\textbf{+ AdamW}) or anchor-guided gradient coordination (\textbf{+ DriveOptimizer}; Section~\ref{sec:drive-optimizer}).

\subsection{Representation-Stage Configuration Comparison}\label{sec:exp_components}

\begin{table}[tbp]
\centering
\caption{Representation-stage comparison under a fixed 64-token online scene bottleneck across all 7,510 validation frames. \textbf{ESD-Nav} adds the asymmetric \texttt{32G+32N} allocation, \textbf{ESD-Fut} adds the training-only residual world model on \texttt{64G}, and \textbf{ESD-Rep} combines both. Displacement errors are in meters; safety, compliance, and progress metrics are in percentages. Bold marks the best result per column.}
\label{tab:exp_components}
\small
\setlength{\tabcolsep}{4.5pt}
\begin{tabular*}{\textwidth}{@{\extracolsep{\fill}}lrrrrrrrrrr@{}}
\toprule
Configuration & \multicolumn{4}{c}{Displacement Error (m) $\downarrow$} & \multicolumn{3}{c}{Collision-Free ($\text{NC}$, \%) $\uparrow$} & \multicolumn{3}{c}{Compliance / Prog.\ (\%) $\uparrow$} \\
\cmidrule(lr){2-5} \cmidrule(lr){6-8} \cmidrule(lr){9-11}
 & ADE3 & ADE5 & FDE3 & FDE5 & Dyn. & Stat. & Total & DAC & TTC & EP \\
\midrule
Baseline (\texttt{64G}) & 0.46 & 1.06 & 1.19 & 2.73 & 94.15 & 96.92 & 91.12 & 98.48 & 82.94 & 95.77 \\
ESD-Nav (\texttt{32G+32N}) & 0.42 & 0.95 & 1.07 & 2.41 & 96.21 & 97.86 & 94.09 & \textbf{98.58} & 85.65 & 96.18 \\
ESD-Fut (\texttt{64G}) & 0.44 & 1.02 & 1.14 & 2.61 & 95.18 & 97.40 & 92.60 & 98.27 & 83.38 & 95.56 \\
ESD-Rep (\texttt{32G+32N}) & \textbf{0.41} & \textbf{0.92} & \textbf{1.04} & \textbf{2.33} & \textbf{97.31} & \textbf{97.96} & \textbf{95.27} & 98.43 & \textbf{87.35} & \textbf{96.44} \\
\bottomrule
\end{tabular*}
\end{table}

\textbf{Spatial corridor selectivity (\textbf{ESD-Nav}).} As shown in Table~\ref{tab:exp_components}, reallocating half of the 64 scene tokens to corridor-anchored navigation queries (\textbf{ESD-Nav}) reduces $\text{ADE}_5$/$\text{FDE}_5$ by $10.64\%/11.63\%$ ($1.06/2.73\,\text{m}\to 0.95/2.41\,\text{m}$) while raising $\text{Total NC}$ by $2.97\text{ pp}$ ($91.12\%\to 94.09\%$) and $\text{TTC}$ by $2.71\text{ pp}$. Because total token capacity remains fixed at 64, these simultaneous gains in trajectory fidelity and obstacle clearance indicate that a homogeneous global bottleneck (\texttt{64G}) spreads attention too thinly across the BEV canvas, whereas corridor-anchored queries concentrate high-resolution capacity along the ego's intended maneuver corridor while preventing navigation signals from leaking into global scene tokens.

\textbf{Effect of the lightweight residual world model and spatial-temporal synergy (\textbf{ESD-Fut} and \textbf{ESD-Rep}).} On the global-only bottleneck, adding the training-only residual world model (\textbf{ESD-Fut}) reduces $\text{ADE}_5$/$\text{FDE}_5$ by $4.33\%/4.18\%$ and improves $\text{Total NC}$ by $1.48\text{ pp}$ (driven primarily by a $1.03\text{ pp}$ gain in $\text{Dyn.\ NC}$) without altering the online network. Combining both mechanisms in \textbf{ESD-Rep} yields complementary improvements across displacement, collision, and progress metrics (while maintaining comparable $\text{DAC}$ at $98.43\%$ vs.\ $98.48\%$): relative to \textbf{Baseline}, \textbf{ESD-Rep} lowers $\text{ADE}_5$/$\text{FDE}_5$ by $13.53\%/14.47\%$ (to $0.92/2.33\,\text{m}$) and elevates $\text{Total NC}$ by $4.15\text{ pp}$ (to $95.27\%$). These results are consistent with ESD's asymmetric information flow (Eq.~\ref{eq:overview-pathway}): because the residual world model reads out exclusively from $Z_G$ atop detached current features, it forces the 32 route-agnostic global tokens to capture short-horizon agent state transitions ($\text{Dyn.\ NC}$ rises from $96.21\%$ in \textbf{ESD-Nav} to $97.31\%$ in \textbf{ESD-Rep}), which are then integrated with local corridor geometry by $Z_N$ via unidirectional $G\to N$ attention.

\subsection{Behavioral Post-Training and Gradient Coordination Analysis}\label{sec:exp_posttraining}

\begin{table}[tbp]
\centering
\caption{Behavioral post-training comparison on the \textbf{Baseline} (\texttt{64G}) and \textbf{ESD-Rep} (\texttt{32G+32N} + residual world model) backbones across all 7,510 validation frames. \textbf{DriveOptimizer} reduces displacement errors across both backbones while maintaining high collision-free rates ($\text{NC}$) relative to linear scalarization (\textbf{+ AdamW}). Underlined values mark the best result within the \textbf{Baseline} family; bold marks the best overall.}
\label{tab:exp_posttraining}
\footnotesize
\setlength{\tabcolsep}{3pt}
\begin{tabular*}{\textwidth}{@{\extracolsep{\fill}}lrrrrrrrrrr@{}}
\toprule
Checkpoint & \multicolumn{4}{c}{Displacement Error (m) $\downarrow$} & \multicolumn{3}{c}{Collision-Free ($\text{NC}$, \%) $\uparrow$} & \multicolumn{3}{c}{Compliance / Prog.\ (\%) $\uparrow$} \\
\cmidrule(lr){2-5} \cmidrule(lr){6-8} \cmidrule(lr){9-11}
 & ADE3 & ADE5 & FDE3 & FDE5 & Dyn. & Stat. & Total & DAC & TTC & EP \\
\midrule
Baseline (\texttt{64G}) & 0.46 & 1.06 & 1.19 & 2.73 & 94.15 & 96.92 & 91.12 & 98.48 & 82.94 & 95.77 \\
Baseline + AdamW & 0.46 & 1.05 & 1.18 & 2.67 & \underline{95.98} & \underline{97.60} & \underline{93.60} & 98.06 & 84.46 & \underline{96.36} \\
Baseline + DriveOptimizer & \underline{0.44} & \underline{1.01} & \underline{1.13} & \underline{2.58} & 95.86 & 97.46 & 93.32 & \underline{98.55} & \underline{85.31} & 95.91 \\
\midrule
ESD-Rep (\texttt{32G+32N}) & 0.41 & 0.92 & 1.04 & 2.33 & 97.31 & 97.96 & 95.27 & 98.43 & 87.35 & 96.44 \\
ESD-Rep + AdamW & \textbf{0.38} & 0.84 & 0.95 & 2.10 & \textbf{98.85} & \textbf{98.32} & \textbf{97.18} & 98.58 & \textbf{90.07} & \textbf{96.50} \\
ESD-Rep + DriveOptimizer & \textbf{0.38} & \textbf{0.83} & \textbf{0.94} & \textbf{2.09} & 98.71 & 98.03 & 96.74 & \textbf{98.64} & 89.15 & 96.25 \\
\bottomrule
\end{tabular*}
\end{table}

\textbf{The imitation--safety trade-off under linear scalarization.} Table~\ref{tab:exp_posttraining} evaluates behavioral post-training by reporting multi-horizon displacement errors alongside decomposed collision-free rates. Under conventional multi-task scalarization (\textbf{+ AdamW}), summing auxiliary safety and comfort losses directly with imitation improves collision avoidance, but unconstrained repulsive gradients from obstacle and curb potentials often oppose demonstration regression. This contention is pronounced on the global-only \textbf{Baseline} backbone (top block of Table~\ref{tab:exp_posttraining}): while \textbf{Baseline + AdamW} raises $\text{Total NC}$ by $2.48\text{ pp}$ ($91.12\%\to 93.60\%$), it leaves three-second precision unchanged ($\text{ADE}_3 = 0.46\,\text{m}$), reduces drivable-area compliance ($\text{DAC}$ drops by $0.42\text{ pp}$ to $98.06\%$), and yields only marginal five-second error reductions ($1.39\%$ in $\text{ADE}_5$ and $2.06\%$ in $\text{FDE}_5$).

\textbf{Decoupling safety gains from imitation drift via DriveOptimizer.} Replacing linear scalarization with anchor-guided gradient coordination (\textbf{+ DriveOptimizer}) mitigates this trade-off across both backbones:
\begin{enumerate}
  \item \emph{On the \texttt{64G} Baseline backbone:} \textbf{Baseline + DriveOptimizer} maintains collision-free rates close to \textbf{Baseline + AdamW} (within $0.12\text{--}0.28\text{ pp}$ across $\text{Dyn.}$, $\text{Stat.}$, and $\text{Total NC}$), improves $\text{TTC}$ ($85.31\%$ vs.\ $84.46\%$), and restores $\text{DAC}$ ($98.55\%$). At the same time, it reduces $\text{ADE}_5$/$\text{FDE}_5$ by $5.22\%/5.39\%$ ($1.06/2.73\to 1.01/2.58\,\text{m}$), compared with $1.39\%/2.06\%$ under \textbf{AdamW}.
  \item \emph{On the \texttt{32G+32N} ESD-Rep backbone:} Behavioral post-training lifts $\text{Dyn.\ NC}$ above $98.7\%$ and $\text{Stat.\ NC}$ above $98.0\%$ for both optimizers, cutting remaining dynamic collision incidences by more than two-thirds relative to the post-trained \textbf{Baseline} models. Within this high-safety regime, \textbf{ESD-Rep + DriveOptimizer} presents a modest precision--safety trade-off against \textbf{ESD-Rep + AdamW}: it achieves the lowest displacement errors across all four horizons ($\text{ADE}_3=0.38\,\text{m}$, $\text{ADE}_5=0.83\,\text{m}$, $\text{FDE}_3=0.94\,\text{m}$, $\text{FDE}_5=2.09\,\text{m}$) and the highest $\text{DAC}$ ($98.64\%$), at the cost of $0.44\text{ pp}$ lower $\text{Total NC}$ ($96.74\%$ vs.\ $97.18\%$). Overall, progressing from \textbf{Baseline} to \textbf{ESD-Rep + DriveOptimizer} reduces $\text{ADE}_5$/$\text{FDE}_5$ by $21.85\%/23.47\%$ and increases $\text{Total NC}$ by $5.62\text{ pp}$ on the same training corpus and 64-token online budget.
\end{enumerate}

\subsection{Action-Stratified Joint Trajectory and Safety Analysis}\label{sec:exp_actions}

\begin{table}[tbp]
\centering
\caption{Action-stratified joint comparison of five-second average and final displacement errors ($\text{ADE}_5\downarrow$, $\text{FDE}_5\downarrow$, in meters) and collision-free rate ($\text{NC}\uparrow$, in \%) across the four representation-stage configurations over all 7,510 validation frames. Bold marks the best result among representation-stage models within each metric column.}
\label{tab:exp_actions}
\footnotesize
\setlength{\tabcolsep}{2.5pt}
\begin{tabular*}{\textwidth}{@{\extracolsep{\fill}}lrrrrrrrrrrrrr@{}}
\toprule
Action & Frames & \multicolumn{3}{c}{Baseline (\texttt{64G})} & \multicolumn{3}{c}{ESD-Nav (\texttt{32G+32N})} & \multicolumn{3}{c}{ESD-Fut (\texttt{64G})} & \multicolumn{3}{c}{ESD-Rep (\texttt{32G+32N})} \\
\cmidrule(lr){3-5} \cmidrule(lr){6-8} \cmidrule(lr){9-11} \cmidrule(lr){12-14}
 & & ADE5 & FDE5 & NC & ADE5 & FDE5 & NC & ADE5 & FDE5 & NC & ADE5 & FDE5 & NC \\
\midrule
Right turn & 1,492 & 0.85 & 2.23 & 93.57 & \textbf{0.81} & \textbf{2.09} & 94.84 & 0.82 & 2.14 & 94.37 & \textbf{0.81} & 2.10 & \textbf{96.11} \\
Heavy deceleration & 1,456 & 1.55 & 4.02 & 83.31 & 1.28 & 3.29 & 90.59 & 1.49 & 3.87 & 86.61 & \textbf{1.23} & \textbf{3.12} & \textbf{92.31} \\
Left turn & 1,121 & 0.83 & 2.18 & 94.38 & 0.82 & 2.12 & 96.43 & 0.79 & 2.06 & 96.61 & \textbf{0.73} & \textbf{1.91} & \textbf{96.97} \\
Left lane change & 1,013 & 1.12 & 2.86 & 90.03 & \textbf{1.02} & \textbf{2.60} & 92.60 & 1.10 & 2.82 & 91.02 & 1.03 & 2.63 & \textbf{93.09} \\
Right lane change & 911 & 1.18 & 2.94 & 87.93 & 1.04 & 2.57 & 92.65 & 1.06 & 2.59 & 89.79 & \textbf{0.95} & \textbf{2.28} & \textbf{94.62} \\
Stopping & 469 & 0.78 & 1.95 & 96.59 & \textbf{0.62} & \textbf{1.49} & 96.38 & 0.79 & 2.08 & 96.59 & 0.65 & 1.70 & \textbf{97.87} \\
Starting & 444 & 0.74 & 2.08 & 96.17 & \textbf{0.64} & \textbf{1.79} & \textbf{98.20} & 0.74 & 2.03 & 96.85 & 0.69 & 1.94 & 97.97 \\
Other & 379 & 1.03 & 2.51 & \textbf{99.47} & \textbf{1.02} & 2.46 & 98.94 & 1.03 & 2.48 & 98.94 & \textbf{1.02} & \textbf{2.41} & 99.21 \\
Lead-vehicle stopping & 203 & 0.93 & 2.03 & 93.60 & 0.84 & 1.76 & 92.12 & 0.85 & 1.88 & 91.63 & \textbf{0.74} & \textbf{1.59} & \textbf{96.55} \\
U-turn & 22 & 1.20 & 3.57 & 72.73 & 0.97 & 2.80 & \textbf{86.36} & 1.11 & 3.41 & 81.82 & \textbf{0.86} & \textbf{2.53} & \textbf{86.36} \\
\midrule
All frames & 7,510 & 1.06 & 2.73 & 91.12 & 0.95 & 2.41 & 94.09 & 1.02 & 2.61 & 92.60 & \textbf{0.92} & \textbf{2.33} & \textbf{95.27} \\
\bottomrule
\end{tabular*}
\end{table}

\textbf{Complementary spatial and temporal gains across maneuvers (Table~\ref{tab:exp_actions}).} At the representation stage, both \textbf{ESD-Nav} and \textbf{ESD-Rep} lower $\text{ADE}_5$ and $\text{FDE}_5$ relative to \textbf{Baseline} across all 10 categories, while their collision profiles reveal a clear division of labor. \textbf{ESD-Nav} improves $\text{NC}$ in 7 of the 9 interactive \textbf{Action} categories, showing the largest gains in lateral and turning maneuvers such as \textbf{Right lane change} ($87.93\%\to 92.65\%$), but exhibits slight regressions in longitudinal braking (\textbf{Stopping}: $96.59\%\to 96.38\%$; \textbf{Lead-vehicle stopping}: $93.60\%\to 92.12\%$), where static spatial features alone under-constrain lead-vehicle deceleration. Adding the residual world model in \textbf{ESD-Rep} resolves both longitudinal cases ($97.87\%$ and $96.55\%$) and improves $\text{NC}$ across all nine interactive categories. Among major maneuver classes, the strongest joint error and collision reductions appear in high-interaction regimes such as \textbf{Heavy deceleration} ($20.6\%/22.3\%$ lower $\text{ADE}_5$/$\text{FDE}_5$, $+9.00\text{ pp}$ $\text{NC}$) and \textbf{Right lane change} ($19.8\%/22.3\%$, $+6.69\text{ pp}$ $\text{NC}$), with consistent improvements extending to rare maneuvers such as the 22-frame \textbf{U-turn} subset.

\textbf{Mitigating multi-task trajectory drift across maneuvers (Table~\ref{tab:exp_actions_post}).} Comparing Table~\ref{tab:exp_actions_post} with Table~\ref{tab:exp_actions} reveals three consistent post-training patterns:
\begin{enumerate}
  \item \emph{Repulsive drift under naive scalarization:} Fine-tuning with \textbf{Baseline + AdamW} degrades both $\text{ADE}_5$ and $\text{FDE}_5$ relative to the pre-post-trained \textbf{Baseline} in 7 of 10 categories (particularly turns, lane changes, and stopping transitions), as unconstrained repulsive obstacle and curb gradients deflect curved trajectories away from expert demonstrations. Even on \textbf{ESD-Rep}, \textbf{AdamW} slightly degrades \textbf{Left turn} precision ($0.73/1.91\to 0.75/1.98\,\text{m}$).
  \item \emph{Broad precision recovery on Baseline:} On the \texttt{64G} backbone, \textbf{Baseline + DriveOptimizer} improves or matches $\text{ADE}_5$ and $\text{FDE}_5$ relative to \textbf{Baseline + AdamW} across all 10 categories while matching or improving $\text{NC}$ in 6 of 10 categories, reversing \textbf{AdamW}'s degradation on braking and launch maneuvers such as \textbf{Lead-vehicle stopping} ($26.8\%/28.7\%$ lower errors and $+1.97\text{ pp}$ $\text{NC}$).
  \item \emph{Category-level trade-offs on ESD-Rep:} Relative to \textbf{ESD-Rep + AdamW}, \textbf{ESD-Rep + DriveOptimizer} improves or matches $\text{ADE}_5$ and $\text{FDE}_5$ individually in 8/10 categories and jointly in 7/10 categories, eliminating \textbf{AdamW}'s \textbf{Left turn} drift ($0.72/1.88\,\text{m}$ vs.\ $0.75/1.98\,\text{m}$) while achieving top accuracy and safety on \textbf{Stopping} ($100.00\%$ $\text{NC}$) and \textbf{Lead-vehicle stopping} ($99.51\%$ $\text{NC}$), with modest category-dependent $\text{NC}$ trade-offs in lane changes and heavy deceleration.
\end{enumerate}

\begin{table}[tbp]
\centering
\caption{Action-stratified joint comparison of five-second average and final displacement errors ($\text{ADE}_5\downarrow$, $\text{FDE}_5\downarrow$, in meters) and collision-free rate ($\text{NC}\uparrow$, in \%) across behavioral post-training configurations over all 7,510 validation frames. \textbf{DriveOptimizer} (abbreviated \textbf{DriveOpt.}) improves $\text{ADE}_5$ and $\text{FDE}_5$ in most \textbf{Action} categories, with category-dependent trade-offs in collision-free rates. Underlined values denote the best result within the \texttt{64G} \textbf{Baseline} post-training pair; bold values denote the best result among post-trained models.}
\label{tab:exp_actions_post}
\footnotesize
\setlength{\tabcolsep}{2.5pt}
\begin{tabular*}{\textwidth}{@{\extracolsep{\fill}}lrrrrrrrrrrrrr@{}}
\toprule
Action & Frames & \multicolumn{3}{c}{Baseline + AdamW} & \multicolumn{3}{c}{Baseline + DriveOpt.} & \multicolumn{3}{c}{ESD-Rep + AdamW} & \multicolumn{3}{c}{ESD-Rep + DriveOpt.} \\
\cmidrule(lr){3-5} \cmidrule(lr){6-8} \cmidrule(lr){9-11} \cmidrule(lr){12-14}
 & & ADE5 & FDE5 & NC & ADE5 & FDE5 & NC & ADE5 & FDE5 & NC & ADE5 & FDE5 & NC \\
\midrule
Right turn & 1,492 & \underline{0.88} & \underline{2.29} & 93.83 & \underline{0.88} & \underline{2.29} & \underline{93.90} & \textbf{0.77} & \textbf{1.99} & \textbf{96.65} & \textbf{0.77} & \textbf{1.99} & 96.38 \\
Heavy deceleration & 1,456 & 1.31 & 3.28 & \underline{92.38} & \underline{1.26} & \underline{3.15} & 91.48 & \textbf{0.95} & \textbf{2.27} & \textbf{97.73} & 0.96 & 2.36 & 97.32 \\
Left turn & 1,121 & \underline{0.88} & \underline{2.36} & \underline{95.18} & \underline{0.88} & \underline{2.36} & 94.65 & 0.75 & 1.98 & \textbf{98.57} & \textbf{0.72} & \textbf{1.88} & 98.48 \\
Left lane change & 1,013 & 1.17 & 3.02 & \underline{91.02} & \underline{1.16} & \underline{2.95} & 90.23 & \textbf{1.00} & 2.55 & \textbf{94.87} & \textbf{1.00} & \textbf{2.53} & 92.99 \\
Right lane change & 911 & 1.23 & 3.06 & 89.57 & \underline{1.20} & \underline{2.98} & \underline{89.90} & 0.92 & 2.20 & \textbf{95.17} & \textbf{0.91} & \textbf{2.18} & 94.73 \\
Stopping & 469 & 0.73 & 1.82 & \underline{99.15} & \underline{0.65} & \underline{1.71} & \underline{99.15} & 0.60 & 1.64 & \textbf{100.00} & \textbf{0.56} & \textbf{1.51} & \textbf{100.00} \\
Starting & 444 & 0.83 & 2.25 & \underline{96.17} & \underline{0.73} & \underline{2.04} & 95.27 & \textbf{0.64} & 1.75 & \textbf{97.75} & 0.65 & \textbf{1.74} & \textbf{97.75} \\
Other & 379 & 1.10 & 2.74 & 98.94 & \underline{1.04} & \underline{2.54} & \underline{\textbf{99.47}} & 1.04 & \textbf{2.47} & 99.21 & \textbf{1.03} & 2.48 & 98.94 \\
Lead-vehicle stopping & 203 & 0.96 & 2.07 & 95.07 & \underline{0.70} & \underline{1.47} & \underline{97.04} & 0.49 & 0.95 & 98.52 & \textbf{0.48} & \textbf{0.94} & \textbf{99.51} \\
U-turn & 22 & 1.01 & 2.79 & \underline{86.36} & \underline{0.81} & \underline{2.18} & \underline{86.36} & 0.45 & 0.97 & \textbf{95.45} & \textbf{0.41} & \textbf{0.95} & \textbf{95.45} \\
\midrule
All frames & 7,510 & 1.05 & 2.67 & \underline{93.60} & \underline{1.01} & \underline{2.58} & 93.32 & 0.84 & 2.10 & \textbf{97.18} & \textbf{0.83} & \textbf{2.09} & 96.74 \\
\bottomrule
\end{tabular*}
\end{table}

\subsection{Online Inference Complexity and Runtime Efficiency}\label{sec:exp_efficiency}

\begin{table}[htbp]
\centering
\caption{Online parameter counts, core complexity ($\text{1 MAC}=\text{2 FLOPs}$), peak memory, and single-sample GPU latency ($\text{batch size}=1$, FP32, A100-80GB). \emph{Train-Only} parameters belong to the residual world model and receive zero forward invocations at inference.}
\label{tab:exp_efficiency}
\footnotesize
\setlength{\tabcolsep}{5pt}
\begin{tabular*}{\textwidth}{@{\extracolsep{\fill}}lrrrrrr@{}}
\toprule
Configuration & \shortstack{Online\\Params (M)} & \shortstack{Train-Only\\Params (M)} & \shortstack{Total\\Params (M)} & \shortstack{Core\\MACs (G)} & \shortstack{GPU Latency\\$p_{50}/p_{95}$ (ms)} & \shortstack{Peak Mem.\\(MiB)} \\
\midrule
Baseline (\texttt{64G}) & 10.07 & 0.00 & 10.07 & 11.81 & 15.06 / 15.33 & 273.8 \\
ESD-Nav (\texttt{32G+32N}) & 10.21 & 0.00 & 10.21 & 11.84 & 17.85 / 17.95 & 274.3 \\
ESD-Fut (\texttt{64G}) & 10.07 & 0.62 & 10.70 & 11.81 & 15.33 / 15.41 & 276.4 \\
ESD-Rep (\texttt{32G+32N}) & 10.21 & 0.62 & 10.83 & 11.84 & 18.23 / 18.29 & 276.9 \\
\bottomrule
\end{tabular*}
\end{table}

\textbf{Online footprint and zero-compute offline supervision.} Table~\ref{tab:exp_efficiency} profiles active inference parameters, core multiply-accumulate operations (\emph{Core MACs}), peak GPU memory, and single-sample wall-clock latency ($\text{batch size}=1$, FP32) on an NVIDIA A100-SXM4-80GB GPU. Comparing matched bottleneck pairs (\textbf{ESD-Fut} vs.\ \textbf{Baseline}; \textbf{ESD-Rep} vs.\ \textbf{ESD-Nav}) confirms that the residual world model adds zero online parameters ($10.07\,\text{M}$ for \texttt{64G}; $10.21\,\text{M}$ for \texttt{32G+32N}) and zero core MACs ($11.81\,\text{G}$ and $11.84\,\text{G}$). In the unpruned training checkpoints profiled here, the inactive $0.62\,\text{M}$ world-model weights remain resident in GPU memory (accounting for the $+2.6\,\text{MiB}$ peak-memory offset) while recording zero forward invocations, and the minor $0.27\text{--}0.38\,\text{ms}$ difference reflects uncompiled eager runtime variance; these modules are stripped prior to deployment, and \textbf{DriveOptimizer} likewise modifies only offline updates. Reallocating the 64-token Q-Former from \texttt{64G} to \texttt{32G+32N} adds only $0.14\,\text{M}$ ($+1.34\%$) online parameters and $+0.26\%$ core MACs, yielding an uncompiled eager $p_{50}$ latency of $18.23\,\text{ms}$ ($\sim 55\,\text{Hz}$) within $276.9\,\text{MiB}$ peak memory, comfortably inside standard $10\,\text{Hz}$ ($100\,\text{ms}$) control budgets.

\FloatBarrier
\subsection{Qualitative Analysis and Real-Road Visualizations}\label{sec:exp_qualitative}

\begin{figure}[htbp]
\centering
\includegraphics[width=0.85\textwidth]{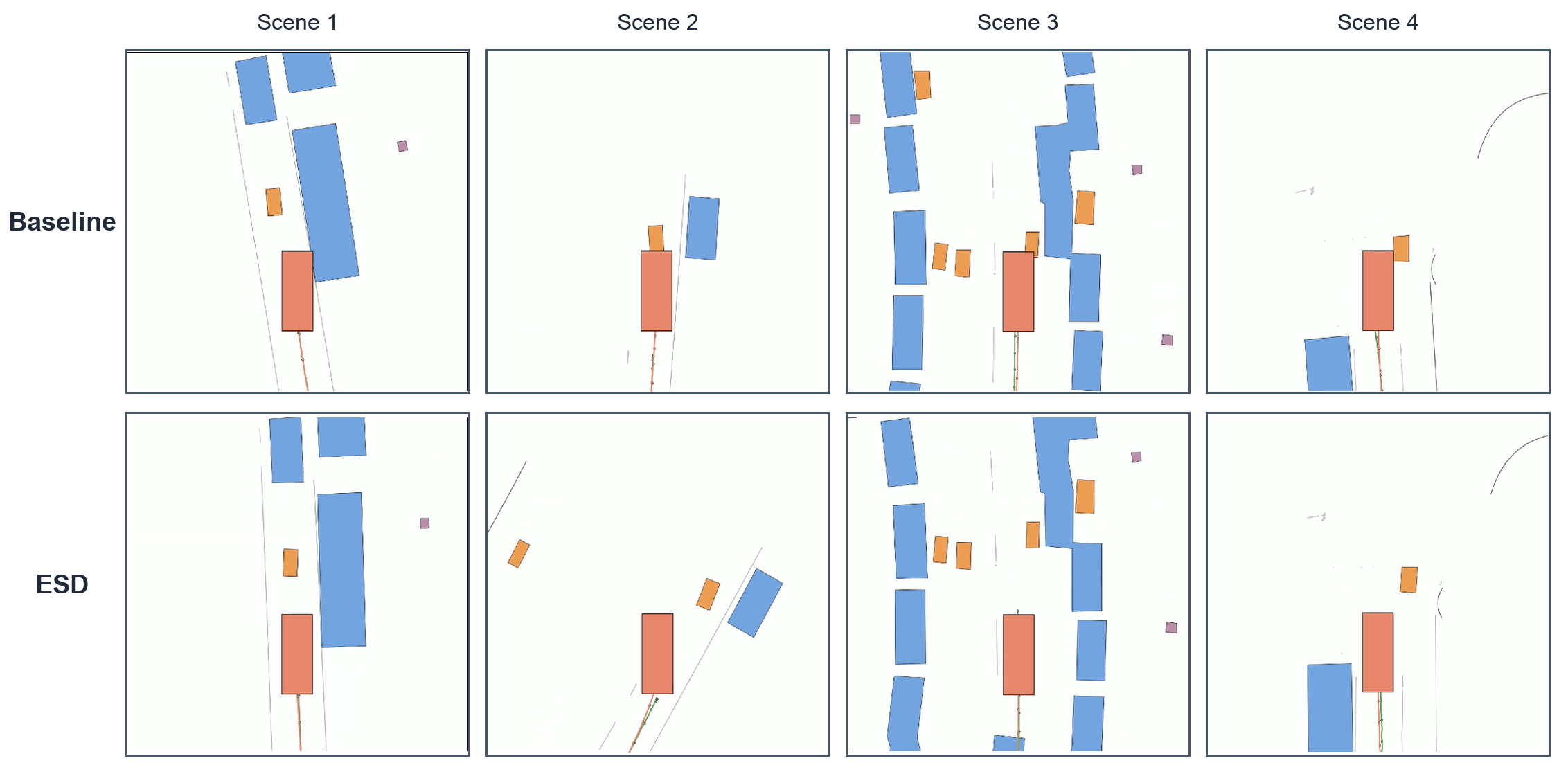}
\caption{Qualitative bird's-eye-view (BEV) comparison across four interactive traffic scenarios between \textbf{Baseline} (\texttt{64G}, top row) and \textbf{ESD-Rep} (\texttt{32G+32N} with the residual world model, bottom row; labeled \textbf{ESD} in the figure). The central coral rectangle denotes the ego vehicle footprint, and surrounding colored polygons represent neighboring traffic participants. Compared with \textbf{Baseline}, whose planned ego footprints overlap or nearly contact adjacent agent polygons in dense traffic, \textbf{ESD-Rep} maintains clearer geometric separation around neighboring participants.}
\label{fig:exp_bev}
\end{figure}

\textbf{BEV obstacle separation.} Figure~\ref{fig:exp_bev} compares bird's-eye-view planning geometry between \textbf{Baseline} and \textbf{ESD-Rep} (labeled \textbf{ESD} in the figure) across four dense interaction scenarios involving large vehicles and vulnerable road users. Whereas \textbf{Baseline} exhibits footprint overlap or near-contact with adjacent agent bounding boxes during close lateral passes, \textbf{ESD-Rep} maintains clearer lateral and longitudinal separation, consistent with the improvements in $\text{Dyn.\ NC}$ and $\text{TTC}$ in Table~\ref{tab:exp_components}.

\begin{figure}[htbp]
\centering
\includegraphics[width=0.90\textwidth]{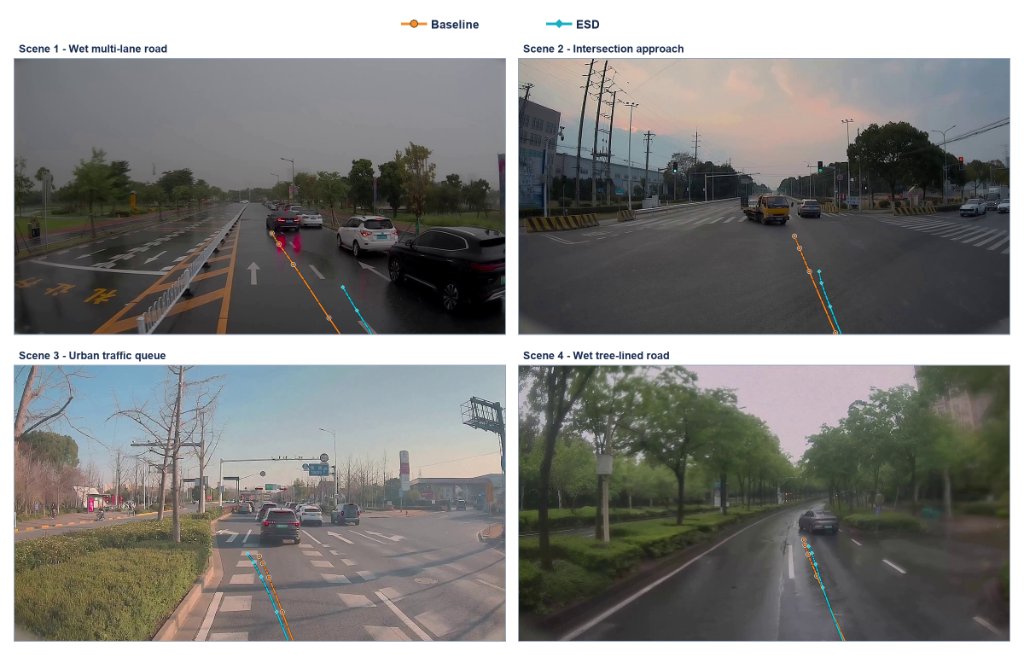}
\caption{Visual comparison of five-second trajectories ($0.2\,\text{s}$ step markers) predicted by \textbf{Baseline} (orange circles) and the full post-trained planner \textbf{ESD-Rep + DriveOptimizer} (labeled \textbf{ESD}, cyan diamonds), overlaid on front-camera images across four real-world driving scenes. Behind braking or queued lead vehicles (Scenes~1--2) and along multi-lane or wet corridors (Scenes~3--4), \textbf{ESD} plans shorter longitudinal horizons behind lead obstacles and stays closer to the lane center than \textbf{Baseline}.}
\label{fig:exp_real_road_comp}
\end{figure}

\textbf{Real-road comparison between Baseline and ESD.} Figure~\ref{fig:exp_real_road_comp} overlays five-second trajectories predicted by \textbf{Baseline} (orange) and the full post-trained planner \textbf{ESD-Rep + DriveOptimizer} (labeled \textbf{ESD}, cyan) onto front-camera images across four real-world scenes: (i)~a wet multi-lane road behind a braking lead sedan, (ii)~an intersection approach behind a decelerating truck at dusk, (iii)~a multi-lane urban traffic queue, and (iv)~vehicle following along a rain-slicked avenue. In Scenes~1 and~2, \textbf{Baseline} extends its $5\,\text{s}$ waypoint horizon close to the rear bumper of the lead vehicle, whereas \textbf{ESD} produces more closely spaced longitudinal waypoints with a shorter forward extent, preserving a larger following buffer. In Scenes~3 and~4, \textbf{ESD} avoids lateral drift toward the adjacent queued vehicle and remains better aligned with the lane corridor, consistent with the quantitative improvements on \textbf{Lead-vehicle stopping}, \textbf{Stopping}, and \textbf{Heavy deceleration} in Tables~\ref{tab:exp_actions}--\ref{tab:exp_actions_post}.

\begin{figure}[htbp]
\centering
\includegraphics[width=0.88\textwidth]{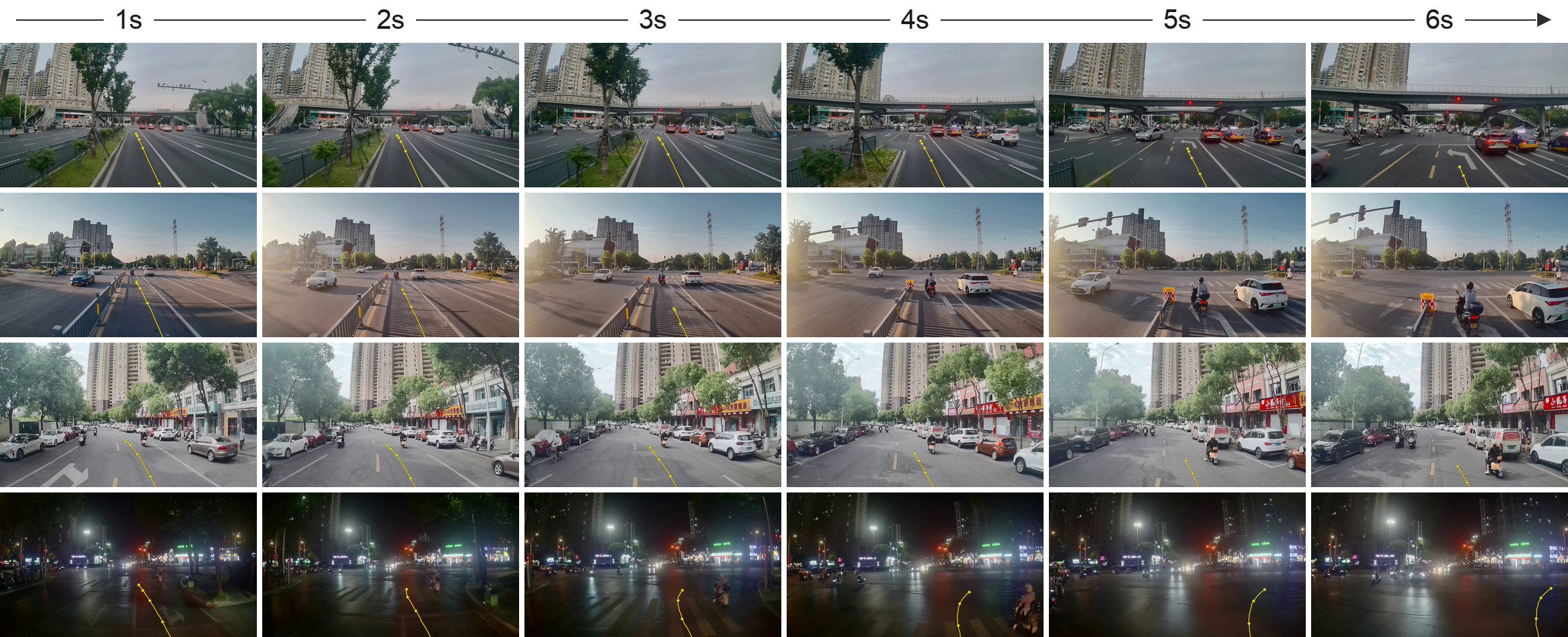}
\caption{Sequential five-second trajectory prediction snapshots from the full post-trained planner (\textbf{ESD-Rep + DriveOptimizer}, denoted \textbf{ESD}) across four real-world driving sequences (rows) over a $6\,\text{s}$ observation window sampled at $1\,\text{s}$ intervals (columns). Yellow curves depict the planned five-second ego trajectories projected onto the front-camera view across daytime, cluttered urban, and nighttime intersection scenes.}
\label{fig:exp_real_road}
\end{figure}

\textbf{Sequential prediction snapshots across diverse road contexts.} Figure~\ref{fig:exp_real_road} visualizes five-second trajectories predicted by \textbf{ESD-Rep + DriveOptimizer} at $1\,\text{s}$ intervals across four $6\,\text{s}$ real-world observation sequences spanning multi-lane intersections, uncontrolled junctions with two-wheelers, narrow streets with parked cars and oncoming cyclists, and nighttime turns. Across consecutive planning frames, the projected trajectories smoothly follow the intended navigation corridor and maintain lateral separation around vulnerable road users.

\FloatBarrier
\section{Related Work}
\label{sec:related-work}

\subsection{End-to-End Autonomous Driving and Navigation Conditioning}

End-to-end (E2E) autonomous driving maps sensor or semantic observations, route intent, and ego kinematics directly to future trajectories or control actions~\cite{transfuser,tcp}. Query-based architectures have standardized the interface between perception and planning: UniAD unifies perception, prediction, and planning through shared BEV queries; VAD adopts vectorized scene tokens for efficient constraint checking; and DriveTransformer processes heterogeneous sensor, agent, and map tokens within a unified transformer~\cite{uniad,vad,drivetransformer}. Recent works further explore generative multi-modal planning~\cite{diffusiondrive,meanfuser}, mixture-of-experts routing~\cite{switch,drivemoe}, and large-scale data or model scaling~\cite{pseudosim,wode2e,emma,s4driver}.

Across these architectures, how navigation intent conditions scene tokens strongly affects spatial selectivity and causal robustness. Injecting route commands only at the planning head can dilute corridor detail inside a fixed scene bottleneck, whereas conditioning all scene tokens globally on navigation encourages route-prior shortcuts~\cite{lead}. ESD addresses this trade-off within a fixed 64-token bottleneck by isolating route-agnostic global context from corridor-anchored navigation queries through unidirectional $G\to N$ attention.

\subsection{Predictive Representation Learning and Driving World Models}

Driving world models endow planners with temporal foresight of traffic evolution along two main paradigms: (i)~\emph{online generative or scoring world models} (e.g., BEVWorld, World4Drive, WoTE, and DriveVLA-W0~\cite{bevworld,world4drive,wote,drivevlaw0}), which roll out future scene states at inference time to score candidate trajectories at the cost of substantial runtime latency; and (ii)~\emph{self-supervised latent or masked world models} (e.g., MIM4D, LAW, and WA-JEPA~\cite{mim4d,law,wajepa}), which predict future backbone features or full observation frames during training.

Online rollouts conflict with strict onboard latency budgets, whereas generic full-scene or latent world models expend capacity reconstructing static background layout without guaranteeing that object dynamics are captured in the planner's compact bottleneck tokens. ESD bridges both paradigms with a lightweight, training-only residual world model that copies static geometry and supervises dynamic foreground transitions strictly through the global planning queries, distilling temporal foresight without incurring online compute.

\subsection{Behavior-Oriented Post-Training and Gradient Coordination}

Pure trajectory imitation suffers from covariate shift and under-constrained higher-order kinematics, motivating recent E2E planners to augment demonstration regression with auxiliary losses for collision avoidance, kinematic consistency, drivable-area compliance, and ride comfort~\cite{uniad,vad,wote,guideflow}. However, hand-crafted auxiliary objectives inevitably encounter ill-posed boundary cases in complex traffic scenes; when summed directly into standard optimizers, their raw gradients can become distorted and interfere destructively with expert demonstrations. For instance, under an impending collision, a geometric repulsion penalty alone cannot disambiguate whether the contextually valid recovery is lateral detouring or longitudinal deceleration, often deflecting updates along arbitrary directions that erode imitation fidelity.

Meanwhile, general-purpose multi-task optimizers (such as GradNorm, MGDA, PCGrad, CAGrad, and FAMO~\cite{gradnorm,mgda,pcgrad,cagrad,famo}) balance task magnitudes or seek conflict-averse descent directions across symmetric objectives, treating all losses as equal peers without a privileged demonstration anchor or domain-specific functional roles. Continuing our supervision-efficiency paradigm on the same training corpus, DriveOptimizer introduces asymmetric, anchor-guided gradient decomposition that aligns kinematic and collision signals with imitation while bounding boundary and comfort corrections within conflict-averse trust regions.

\section{Conclusion}
\label{sec:conclusion}

We formulated supervision efficiency as an orthogonal scaling axis for end-to-end autonomous driving and instantiated it in ESD, a compact BEV-to-trajectory planner operating under a fixed 7.31M-frame corpus, an unchanged perception interface, and a 64-token online scene bottleneck. By combining an asymmetric \texttt{32G+32N} spatial bottleneck, a lightweight training-only residual world model, and anchor-guided behavioral post-training via DriveOptimizer, ESD extracts substantially denser spatial, temporal, and behavioral supervision from each logged observation without expanding inference branches.

On a clip-disjoint benchmark of 7,510 planning frames, ESD reduces five-second displacement errors ($\text{ADE}_5$/$\text{FDE}_5$) by $21.85\%/23.47\%$ and improves the collision-free rate by $5.62$ percentage points (to $96.74\%$) over a homogeneous 64-token baseline, while executing in $18.23\,\text{ms}$ ($p_{50}$) within $10.21\,\text{M}$ active parameters on a single A100 GPU. Future work will investigate supervision-efficiency scaling laws across dataset sizes and extend anchor-guided gradient coordination to closed-loop simulation.

\section{Contributors}
\label{sec:contributors}

\textbf{Advisor:} Wenlong Liao

\textbf{Project Lead:} Hui Xue

\textbf{Contributors:} Zixiang Ren\textsuperscript{*}, Dongxin Fu\textsuperscript{*}, Zhengzhi Yu\textsuperscript{*}, Xiaolei Chen\textsuperscript{*}, Haifeng Shi, Xucheng Guo\textsuperscript{$\dagger$}, Jinhao Chai, Runxi Zhang, Yongbin Huang.

{\small \textsuperscript{*}\,Core contribution. \quad \textsuperscript{$\dagger$}\,Intern at COOWA Tech.}

\smallskip
We also thank the many engineers, data and evaluation specialists, vehicle-testing operators, and colleagues across COOWA Tech whose technical support and day-to-day efforts made this work possible. Although not everyone can be listed individually, their assistance across data curation, infrastructure, experimentation, and on-vehicle deployment is deeply appreciated.

\vspace{1em}
\bibliographystyle{plainnat}
\bibliography{references}

\end{document}